\documentclass[letterpaper]{article}
\usepackage[preprint]{aaai2027}
\usepackage{amsmath,amssymb}
\usepackage[hyphens]{url}
\usepackage{graphicx}
\usepackage{natbib}
\usepackage{caption}
\usepackage{booktabs}
\usepackage{multirow}

\newcommand{\best}[1]{\textbf{#1}}
\newcommand{\secondbest}[1]{\underline{#1}}
\newcommand\shline{\specialrule{0.8pt}{0pt}{0pt}}

\title{Q-Compass: Quality-Anchored Self-Distilled Policy Optimization \\  for  Image Quality Assessment}

\author{
    Qiang Li\textsuperscript{\rm 1}\equalcontrib, Xinjie Zhang\textsuperscript{\rm 1}\equalcontrib,
    Zhuo Chen\textsuperscript{\rm 2}, Axi Niu\textsuperscript{\rm 1},
    Wei Dong\textsuperscript{\rm 3}, Peng Wu\textsuperscript{\rm 1}, Qingsen Yan\textsuperscript{\rm 1}\corresponding
}
\affiliations{
    \textsuperscript{\rm 1}Northwestern Polytechnical University, China\\
    \textsuperscript{\rm 2}Shanghai Jiao Tong University, China\\
    \textsuperscript{\rm 3}Xi'an University of Architecture and Technology, China\\
    mozhu87@mail.nwpu.edu.cn, zhangxinjie@mail.nwpu.edu.cn, chenzhuo123@sjtu.edu.cn,\\
    nax@nwpu.edu.cn, dongwei156@xauat.edu.cn, pengwu@nwpu.edu.cn, qingsenyan@nwpu.edu.cn
}

\begin{document}

\maketitle

\begin{abstract}
Reasoning-based image quality assessment (IQA) methods leverage Group Relative Policy Optimization (GRPO) to improve interpretability and generalization.
However, GRPO optimizes local relative winners within sampled group trajectories and employs only a single final score to reward the entire reasoning process, which fails to sample globally optimal trajectories for challenging cases and provide faithful supervision for the reasoning process.
To address these limitations, we propose \textbf{Q-Compass}, which leverages quality labels to construct a label-conditioned teacher policy to steer trajectory exploration and guide reasoning optimization during reinforcement learning, thereby improving quality-score prediction.
Specifically, a label-directed trajectory exploration strategy samples anchor trajectories near the ground-truth label, effectively exploring valuable label-directed trajectories while maintaining policy compatibility, thereby preventing suboptimal local convergence.
Moreover, label-calibrated reasoning distillation provides label-aware token-level supervision by distilling the label-conditioned teacher policy into the original policy, promoting faithful and quality-calibrated reasoning.
Extensive experiments show that Q-Compass improves score accuracy and generalization, offering a reliable paradigm for reasoning-based IQA.
\end{abstract}

\begin{links}
    \link{Code}{https://github.com/mozhu1/Q-Compass}
\end{links}

\begin{figure}[t]
\centering
\includegraphics[width=\columnwidth]{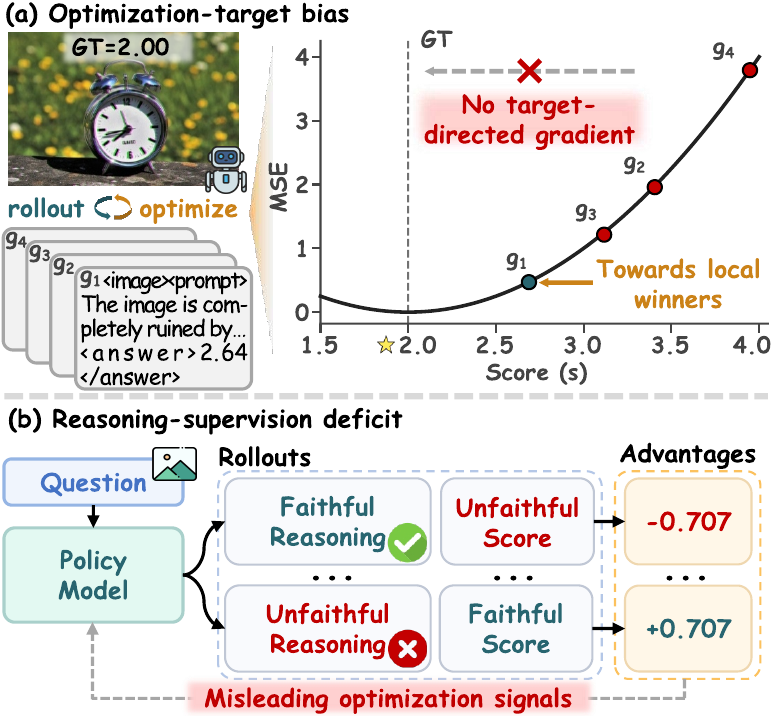}
\caption{Key limitations of GRPO-based reasoning IQA. (a) Optimization-target bias: GRPO focuses optimization toward sampled local winners instead of the global quality label. (b) Reasoning-supervision deficit: outcome-level rewards are propagated across all tokens, enabling terminal score success to reinforce erroneous reasoning paths.}
\label{fig:qcompass}

\end{figure}

\section{Introduction}

Image quality assessment (IQA) aims to predict human-perceived visual quality, helping guide and evaluate downstream vision tasks~\cite{chen2026dynacartoon,shi2026hvicidnetplus,zhou2026hdr,pmlr-v306-tu26e}.
From traditional no-reference models to modern deep predictors, most IQA methods directly map an image to a scalar score, leaving the judgment process implicit~\cite{mittal2012brisque,ke2021musiq}.
Recent advances in multimodal large language models (MLLMs)~\cite{su2026vau} have shifted this paradigm toward language-centric quality evaluation, enabling models to express quality attributes in natural language~\cite{wu2024qinstruct,sc_agiqa}.
Specifically, Q-Bench~\cite{wu2023qbench} pioneered the use of text-based queries to assess low-level visual perception, while DepictQA~\cite{you2024depictqa} directly formulates IQA as descriptive visual question answering for detailed quality analysis.

Building on this progress, recent reasoning-based IQA methods employ reinforcement learning to train a reason-then-score evaluator.
Q-Insight~\cite{li2025qinsight} applies Group Relative Policy Optimization (GRPO) to visual quality understanding with score and degradation rewards.
VisualQuality-R1~\cite{sun2025visualqualityr1} shows that reinforcement learning to rank can induce explicit quality reasoning.
IE-Critic-R1~\cite{qu2025iecriticr1} extends this paradigm to text-driven image editing quality assessment.
Despite different reward designs, these methods share a common principle: the model is optimized over sampled reasoning-score trajectories rather than scalar predictions alone.
The generated reasoning therefore serves as an intermediate quality representation, organizing visible degradations before score prediction.
This representation makes the judgment process more transparent and reduces reliance on dataset-specific image-to-score shortcuts.
RALI~\cite{zhao2025reasoningrepresentation} further shows that reinforcement learning can convert redundant visual features into compact textual representations with stronger cross-domain alignment, promoting robust generalization.

However, effective reasoning-based IQA requires both accurate score optimization and faithful reasoning learning.
Current R1-style IQA training addresses them with two approximations. First, it constructs optimization preferences from the best available responses within each policy-sampled group, rather than from trajectories anchored to the human quality label. Second, it uses the final-answer reward as trajectory-level supervision for the entire response.
These training behaviors lead to the following two challenges.

The first challenge is \textbf{optimization-target bias}.
GRPO-style objectives optimize locally preferred trajectories within policy-sampled groups, but IQA requires stable convergence toward a continuous human quality label.
As illustrated in Figure~\ref{fig:qcompass}(a), when the human label is 2.0, the sampled group may contain only off-target responses, with the best score around 2.64.
Group-relative rewards then treat this local winner as a positive optimization direction, pushing the policy toward the best sampled trajectory rather than the label-defined global optimum.
The underlying issue is that IQA is a continuous regression task, so policy sampling cannot guarantee label-neighbor trajectories or a stable score contrast.
Consequently, group-relative optimization may improve within-group ranking while failing to drive predicted scores toward the human label, hindering convergence to the global target.

The second challenge is the \textbf{reasoning-supervision deficit}.
Existing R1-style IQA methods evaluate a trajectory by its final score and assign the resulting reward to every token, leaving intermediate reasoning without direct supervision.
Figure~\ref{fig:qcompass}(b) further shows that a trajectory with unfaithful reasoning may receive a high reward if it happens to predict a correct score, leading to wrong reinforcement.
Conversely, a trajectory with faithful quality reasoning may be suppressed when its final sampled score is inaccurate.
The underlying issue is that final-answer rewards are assigned to the whole response, entangling token-level reasoning with endpoint score accuracy.
Consequently, the model can learn incomplete or spurious quality-reasoning patterns, weakening generalization beyond the training distribution.

To address these challenges, we propose \textbf{Q-Compass}, which constructs a label-conditioned policy view as a quality-aware self-teacher during training. This self-teacher steers quality optimization toward the global quality label and guides reasoning learning.
We realize this self-teaching paradigm through two coupled modules:
(1) \textbf{Label-Directed Trajectory Exploration (LDTE)} injects high-value, label-proximate trajectories rarely reached by ordinary policy sampling into group-relative learning. Label-neighborhood anchors direct this exploration toward the global quality label, while original-prompt guidance preserves policy compatibility.
(2) \textbf{Label-Calibrated Reasoning Distillation (LCRD)} combines label-conditioned reasoning distillation with outcome alignment. By matching the student's token distribution to the teacher's along the same trajectories while retaining reward-based score learning, LCRD provides token-level reasoning supervision to previously weakly supervised rollouts.
These two modules are mutually reinforcing: LDTE expands exploration to otherwise-missed label-proximate trajectories, while LCRD builds on these trajectories to calibrate their reasoning paths and final outcomes and further improve their compatibility with the current policy.

Our contributions are summarized as follows:
\begin{itemize}
    \item We propose \textbf{Q-Compass}, pioneering on-policy distillation in reasoning-based IQA via a label-conditioned self-teacher that guides quality optimization and reasoning.
    \item We introduce \textbf{Label-Directed Trajectory Exploration}, which explores high-value trajectories near the quality label that ordinary policy sampling rarely reaches, thereby alleviating optimization-target bias.
    \item We introduce \textbf{Label-Calibrated Reasoning Distillation}, which couples label-conditioned reasoning distillation with outcome alignment to mitigate the reasoning-supervision deficit.
    \item Extensive experiments demonstrate that Q-Compass improves score accuracy, reasoning-score consistency, and cross-dataset generalization for reasoning-enhanced IQA.
\end{itemize}

\begin{figure*}[t]
\centering
\includegraphics[width=\textwidth]{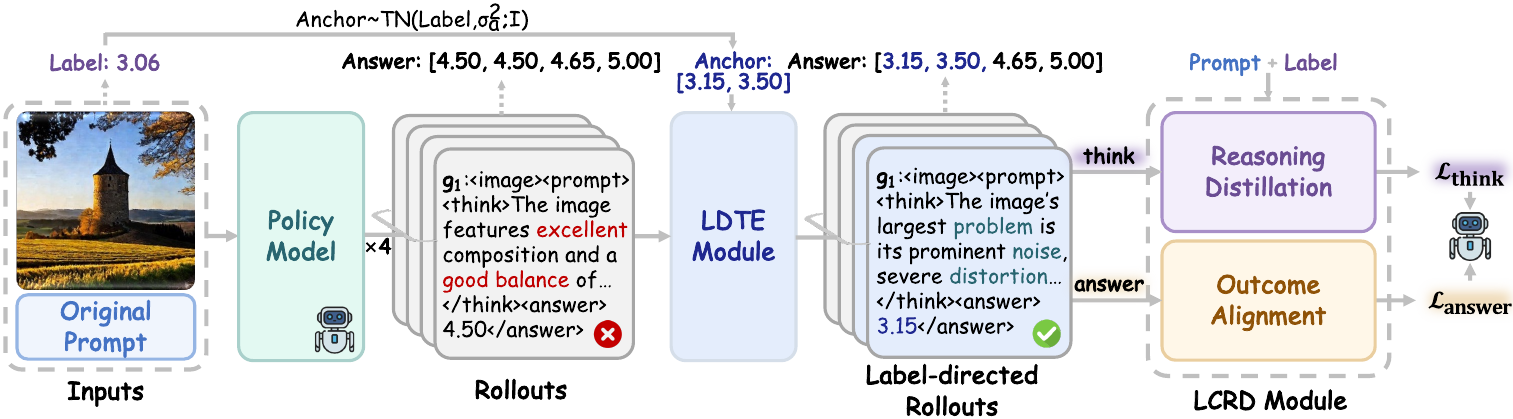}
\caption{Overall framework of Q-Compass. Given a prompt and a training-time quality label, the policy first produces rollouts. LDTE diagnoses weak rollout groups, explores label-directed candidates around the quality label, and inserts high-value selected trajectories to obtain $G^\star$. LCRD then performs reasoning distillation and outcome alignment on the resulting trajectories.}
\label{fig:qcompass-framework}
\end{figure*}

\section{Related Work}

\subsection{Reasoning-Based Image Quality Assessment}
Reasoning-based IQA has recently shifted quality assessment from score-only prediction to a reason-then-score paradigm, where the model first organizes quality evidence and then predicts a human-aligned score~\cite{jia2025refineiqa,yan2027scvaagiqa}.
Q-Insight~\cite{li2025qinsight} applies GRPO to visual quality understanding and jointly optimizes score regression and degradation perception.
VisualQuality-R1~\cite{sun2025visualqualityr1} formulates IQA as reinforcement learning to rank, using continuous fidelity rewards to induce reasoning-aware quality comparison.
RALI~\cite{zhao2025reasoningrepresentation} further shows from a representation perspective that reasoning can serve as a compact quality representation for cross-domain IQA.
Recent work strengthens this paradigm by making reasoning more evidence-aware and task-specific. IQA-T1~\cite{wu2026iqat1} grounds MLLM reasoning in tool-generated observations of low-level degradations, while IE-Critic-R1~\cite{qu2025iecriticr1} introduces an evaluator based on reinforcement learning with verifiable rewards for editing-oriented quality assessment. OmniQuality-R~\cite{lu2025omniqualityr} organizes multi-dimensional quality judgment into structured reasoning, and Q-Hawkeye~\cite{xie2026qhawkeye} studies reliable GRPO-based IQA with uncertainty-aware and perception-aware optimization.
This progression shows that explicit reasoning becomes more reliable when grounded in task-relevant perceptual evidence rather than treated as a free-form explanation.

However, current methods either rely on auxiliary knowledge or powerful external tools, neglecting inherent issues of GRPO training in reasoning-based IQA. Specifically, relative comparisons decouple optimization from continuous subjective scores, while outcome-only rewards leave intermediate reasoning unconstrained. This gap motivates a self-sufficient paradigm to guide GRPO-based reasoning IQA training, thereby enabling global quality optimization and faithful reasoning learning.

\subsection{On-Policy Distillation}
On-policy distillation (OPD) provides trajectory-level supervision to mitigate the distribution mismatch of off-policy approaches~\cite{agarwal2024opd,zhao2026selfdistilledreasoner}.
Early applications of this paradigm transfer reasoning capabilities from stronger external teachers to weaker student models~\cite{bousselham2025vold}.
For instance, VOLD~\cite{bousselham2025vold} transfers text-only reasoning ability to vision-language models through relative policy optimization and OPD.
To bypass external model dependencies, recent multimodal variants construct privileged conditional views of the same model to serve as self-teachers~\cite{yuan2026visionopd,liu2026vaopd,zhu2026rpopsd}.
Specifically, Vision-OPD~\cite{yuan2026visionopd} utilizes evidence-centered crops to produce correct fine-grained answers from a privileged perspective.
VA-OPD~\cite{liu2026vaopd} further refines this process by concentrating distillation on visually informative tokens that depend on fine-grained evidence.

Nevertheless, due to the lack of a powerful teacher capable of perceiving fine-grained low-level vision features and regressing quality scores, an effective paradigm of utilizing OPD to guide reasoning-based image quality assessment training has yet to be explored.
\section{Method}

In this section, we first revisit GRPO-based reasoning IQA, which suffers from two core limitations: \textbf{optimization-target bias} and \textbf{reasoning-supervision deficit}. We then present \textbf{Q-Compass} (Figure~\ref{fig:qcompass-framework}), which leverages a label-conditioned policy view as a training-time self-teacher to steer quality optimization and guide reasoning learning.
\subsection{GRPO-Based Reasoning IQA}

GRPO-based reasoning IQA optimizes sampled reasoning-score trajectories using sequence-level rewards.
Specifically, given an IQA triplet $(x, p, y)$ consisting of an image $x$, a prompt $p$, and the ground-truth score $y$, a generic trajectory $o = (c, s) \sim \pi_\theta(\cdot \mid x, p)$ consists of an intermediate quality reasoning chain $c$ and a predicted score $s$. The policy samples $N$ such trajectories to form a rollout group $G = \{o_i\}_{i=1}^N$.

\subsubsection{Mismatch with Continuous Optimization.}
The first limitation lies in GRPO optimizing relative group-level winners instead of directly pursuing the continuous quality label $y$. While effective for discrete decision spaces, this relative comparison fails in continuous IQA because the policy cannot guarantee label-proximate responses in every rollout group.

Let $[y - \epsilon, y + \epsilon]$ be the tolerance interval with threshold $\epsilon$, and $\pi_\theta(s \mid x, p)$ be the score density under the current policy. The probability $P_{\mathrm{hit}}$ of a rollout falling within this interval is
\begin{equation}
P_{\mathrm{hit}} = \int_{y-\epsilon}^{y+\epsilon} \pi_\theta(s \mid x, p) \,\mathrm{d}s.
\end{equation}
As $\epsilon$ shrinks, this probability becomes extremely low. This difficulty is exacerbated under ambiguous or complex visual inputs, where $\pi_\theta(s \mid x, p)$ flattens or shifts away from $y$, further reducing $P_{\mathrm{hit}}$. This is the optimization-target bias in Figure~\ref{fig:qcompass}(a): GRPO is driven to optimize off-target local winners rather than the global target.

Under threshold-based reward designs, when the policy concentrates its probability mass away from the target label, this continuous exploration failure triggers two critical group-level failure modes. For a sampled rollout group $G$ with scores $\{s_i\}_{i=1}^{N}$:
\begin{itemize}
    \item \textbf{Zero-Reward Deadlock:} When $P_{\mathrm{hit}} \to 0$, the probability $P_{\mathrm{deadlock}}$ that every rollout falls outside the error margin with $|s_i - y| \ge \epsilon$ approaches
    \begin{equation}
    P_{\mathrm{deadlock}} = \left(1 - P_{\mathrm{hit}}\right)^N \to 1.
    \end{equation}
    This all-negative group triggers zero label-directed rewards, locking GRPO into a deadlock with no effective corrective gradients.
    \item \textbf{Gradient Starvation:} If rollouts tightly cluster far from the target, the score span $\Delta_G = \max_i s_i - \min_i s_i$ collapses. This variance decay drives the reward standard deviation toward zero. Since GRPO advantages are normalized by standard deviation, this collapse leaves the relative advantages uninformative, starving the policy of label-directed gradient updates.
\end{itemize}
Consequently, group-relative optimization can improve within-group ranking while failing to guide the policy toward label-proximate quality trajectories.

\subsubsection{Lack of Reasoning Supervision.}
The second limitation stems from coarse credit assignment.
Generating a trajectory $o = (c, s)$ is autoregressive: the policy first produces the reasoning chain $c$ and then predicts the terminal score $s$ conditioned on $c$. This trajectory-level dependency is formulated as
\begin{equation}
\pi_\theta(o \mid x, p) = \pi_\theta(c \mid x, p) \cdot \pi_\theta(s \mid c, x, p).
\end{equation}
The score is therefore not generated independently: an error in $c$ can propagate through this Markov-style generation chain and distort $s$. However, terminal rewards evaluate only $s$ and provide no direct signal about whether $c$ is faithful.

Due to the high entropy of continuous score tokens~\cite{farquhar2024semanticentropy}, final-score-only feedback can also produce mismatched reasoning-score outcomes. Specifically, an incorrect reasoning path $c$ may output a correct score $s\approx y$, causing the entire flawed generation chain to be reinforced. Conversely, a faithful reasoning path may be suppressed when its sampled score deviates from the target. These contradictory credit assignments allow the training reward to increase without improving reasoning quality, leading the policy to internalize spurious reasoning patterns and weakening out-of-distribution generalization, as shown in Figure~\ref{fig:qcompass}(b).

\subsection{Q-Compass Framework}

Q-Compass retains the GRPO backbone while introducing a label-conditioned policy view as a training-only self-teacher.
Specifically, \textbf{Label-Directed Trajectory Exploration (LDTE)} first updates weak rollout groups in $G$ with high-value trajectories explored around the label, yielding $G^\star$ while retaining compatibility with the original policy.
Then, \textbf{Label-Calibrated Reasoning Distillation (LCRD)} learns from $G^\star$ through two branches: a reasoning distillation branch for token-level reasoning supervision and an outcome alignment branch for score learning.

\subsubsection{Label-Directed Trajectory Exploration.}

LDTE serves as the group-repair module of Q-Compass.
Given the original rollout group $G$ and label $y$, LDTE identifies groups with weak target coverage and explores label-directed candidates that ordinary policy rollouts miss, restoring a label-directed optimization signal.
A straightforward strategy is to obtain such trajectories from a stronger MLLM. However, directly injecting external-teacher trajectories can create severe off-policy mismatch: their low current-policy likelihood corrupts relative credit assignment and causes policy degradation or training collapse~\cite{agarwal2024opd}.
LDTE instead uses anchor-conditioned prompts with the current policy to explore those trajectories under policy constraints.

\begin{figure}[t]
\centering
\includegraphics[width=\columnwidth]{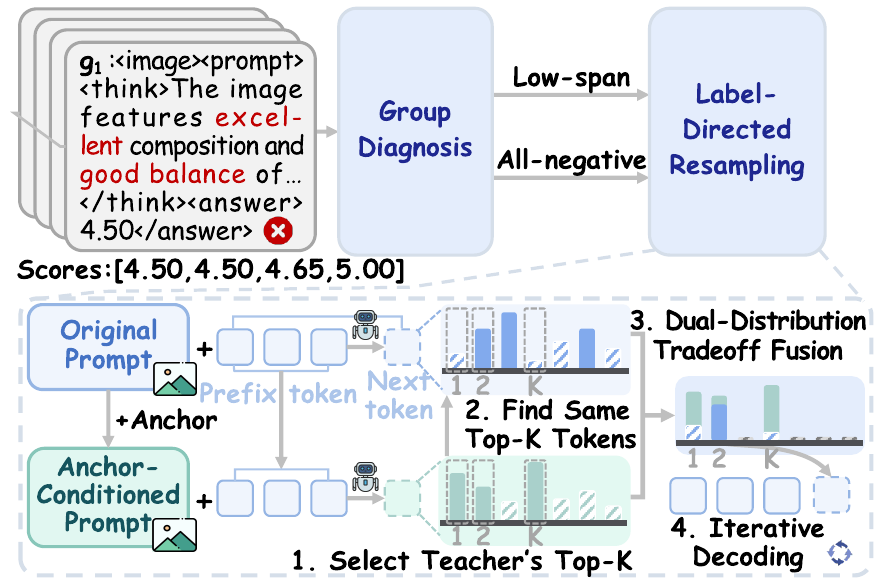}
\caption{Illustration of LDTE. Weak rollout groups trigger label-neighborhood exploration for high-value label-directed trajectories, with original-prompt guidance preserving policy compatibility.}
\label{fig:pctr}
\end{figure}

Concretely, as shown in Figure~\ref{fig:pctr}, LDTE computes the trajectory score error $d_i=|s_i-y|$ and the group score range $\Delta_G$. Groups satisfying $\min_i d_i\ge\epsilon$ are identified as \textbf{zero-reward deadlock} groups, while those satisfying $\Delta_G<\tau_{\mathrm{span}}$ are classified as \textbf{gradient starvation} groups. For these weak groups, LDTE first samples anchor scores from the label neighborhood according to
\begin{equation}
a \sim \operatorname{TN}\left(y, \sigma_a^2; I\right),
\end{equation}
where $\operatorname{TN}(\cdot)$ represents a Gaussian distribution truncated to the target interval $I$. Each anchor $a$ is then incorporated into an anchor-conditioned prompt $p_a=C(p,a)$ to prepare for trajectory generation.

To activate this label-directed exploration while ensuring training stability, LDTE decodes trajectories by fusing next-token probabilities between the anchor-conditioned and original views. Specifically, at decoding step $t$, let $w_{<t}$ be the generated prefix and let $v\in\mathcal{V}$ be a candidate token from the vocabulary $\mathcal{V}$. The anchor-conditioned teacher view and original student view assign $v$ the next-token probabilities $\pi^{\mathrm{T}}(v)=\pi_\theta(v\mid w_{<t},x,p_a)$ and $\pi^{\mathrm{S}}(v)=\pi_\theta(v\mid w_{<t},x,p)$, respectively. LDTE selects the candidate set $K_t\subset\mathcal{V}$ containing the top-$K$ tokens under $\pi^{\mathrm{T}}(v)$, aligns them with their probabilities under $\pi^{\mathrm{S}}(v)$, and computes the dual-view fused decoding score as
\begin{equation}
S_{\mathrm{fuse}}(v) = \Big[\pi^{\mathrm{T}}(v)\Big]^\alpha \cdot \Big[\pi^{\mathrm{S}}(v)\Big]^{1-\alpha}, \quad v \in K_t,
\label{eq:pctr_joint}
\end{equation}
where $\alpha\in[0,1]$ balances target alignment and policy compatibility. The next token is then selected as $w_t=\arg\max_{v\in K_t} S_{\mathrm{fuse}}(v)$.

After completing the decoding process, every qualified response containing a validated reasoning chain $c_i^\star$ and score $s_i^\star$ is reattached to the original image $x$ and prompt $p$ to construct a label-directed trajectory
\begin{equation}
o_i^\star = \operatorname{concat}\left(x, p, c_i^\star, s_i^\star\right).
\end{equation}
LDTE then replaces at most an $\eta$ fraction of each weak group $G$ with these label-directed trajectories $o_i^\star$ to construct the target-enriched group $G^\star$, where $\eta$ is the replacement ratio.

\subsubsection{Label-Calibrated Reasoning Distillation.}

\begin{figure}[t]
\centering
\includegraphics[width=\columnwidth]{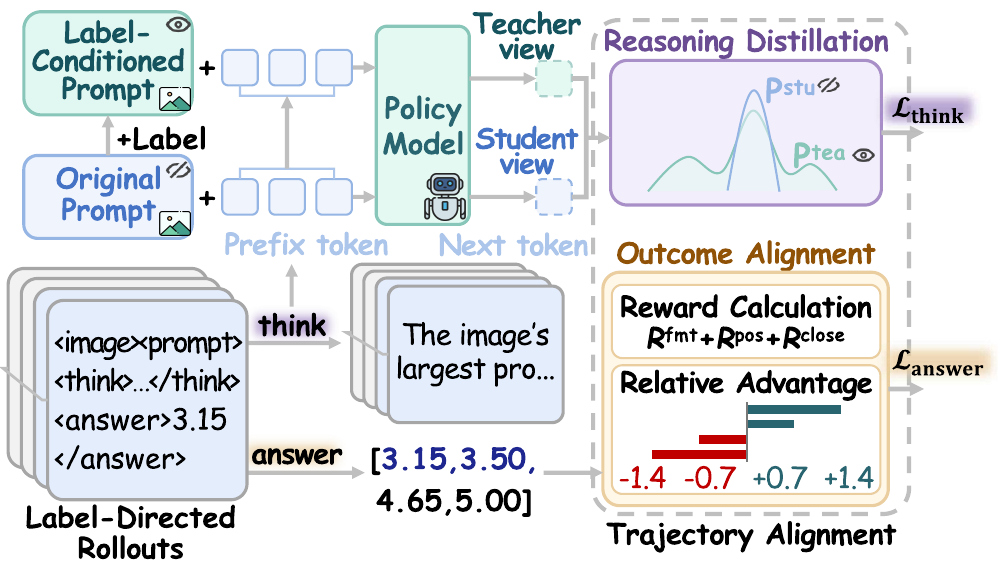}
\caption{Illustration of LCRD. Reverse-KL aligns the original-prompt student and label-conditioned teacher views over reasoning tokens, while outcome alignment directs final scores toward the quality label.}
\label{fig:qcrd}
\end{figure}

As illustrated in Figure~\ref{fig:qcrd}, LCRD performs full-trajectory learning on the repaired group $G^\star$ through two collaborative branches: the reasoning distillation branch calibrates the reasoning chain via a label-conditioned teacher view, and the outcome alignment branch optimizes the final score toward the quality label.

\noindent\textbf{Reasoning Distillation Branch.}
This branch distills token-level reasoning supervision from the label-conditioned teacher view into the original-prompt student view.
For each $o_i^\star \in G^\star$, LCRD constructs $p_y=C(p,y)$ and evaluates the same response tokens through two views of the shared policy.
The original-prompt view yields the student distribution $\pi^{\mathrm{S}}$, whereas the label-conditioned view yields the stop-gradient teacher distribution $\pi^{\mathrm{T}}$.
Sharing response tokens keeps the two views naturally token-aligned.

LCRD supervises the reasoning-token positions $\mathcal{T}_{\mathrm{rea}}$, excluding the final numerical answer, via the mean reverse KL divergence
\begin{equation}
D_{\mathrm{RKL}}(\mathcal{T}) = \frac{1}{|\mathcal{T}|} \sum_{(i,j) \in \mathcal{T}} D_{\mathrm{KL}}\!\left(\pi^{\mathrm{S}}_{i,j} \parallel \pi^{\mathrm{T}}_{i,j}\right).
\label{eq:qcrd_reverse_kl}
\end{equation}
Here, $\pi^{\mathrm{S}}_{i,j} = \pi_\theta(\cdot \mid w^\star_{i,<j}, x, p)$ is the student-view next-token distribution. Its stop-gradient teacher-view counterpart is $\pi^{\mathrm{T}}_{i,j} = \pi_\theta(\cdot \mid w^\star_{i,<j}, x, p_y)$. The think loss is
\begin{equation}
\mathcal{L}_{\mathrm{think}} = D_{\mathrm{RKL}}(\mathcal{T}_{\mathrm{rea}}).
\end{equation}

\noindent\textbf{Outcome Alignment Branch.}
For each trajectory $o_i^\star \in G^\star$, reward-based final-score learning uses
\begin{equation}
R_i = R_i^{\mathrm{fmt}} + R_i^{\mathrm{pos}} + R_i^{\mathrm{close}},
\end{equation}
where $R_i^{\mathrm{fmt}}=1$ for valid formatting and $0$ otherwise, while $R_i^{\mathrm{pos}}=1$ when $d_i=|s_i^\star-y|<\epsilon$ and $0$ otherwise. For these positives, $R_i^{\mathrm{close}}=\max(0,\epsilon-d_i)$ increases as $s_i^\star$ approaches $y$, retaining a continuous label-directed signal. Normalizing $R_i$ within $G^\star$ yields the advantage $A_i$, and the answer loss is
\begin{equation}
\mathcal{L}_{\mathrm{answer}} = -\frac{1}{|G^\star|} \sum_{o_i^\star \in G^\star} \frac{1}{|o_i^\star|} \sum_{j=1}^{|o_i^\star|} \ell_{i,j}.
\end{equation}
Here, the token-level surrogate loss is formulated as
\begin{equation}
\ell_{i,j} = \min\left(\rho_{i,j} A_i, \bar{\rho}_{i,j} A_i\right) - \beta D_{\mathrm{KL}, i, j}.
\label{eq:surrogate}
\end{equation}
In this formulation, $\rho_{i,j}$ and $\bar{\rho}_{i,j}$ represent the policy ratio and its clipped value, respectively, while $\beta$ is the reference-policy KL coefficient. The token-level KL penalty is computed as $D_{\mathrm{KL}, i, j} = D_{\mathrm{KL}}\!\left(\pi_\theta(\cdot \mid w^\star_{i,<j}, x, p) \parallel \pi_{\mathrm{ref}}(\cdot \mid w^\star_{i,<j}, x, p)\right)$ to penalize policy deviation. Finally, the joint LCRD objective on $G^\star$ is
\begin{equation}
\mathcal{L}_{\mathrm{LCRD}} = \mathcal{L}_{\mathrm{answer}} + \lambda_{\mathrm{think}} \mathcal{L}_{\mathrm{think}}.
\end{equation}
Here, $\lambda_{\mathrm{think}}$ balances the two losses.

\section{Experiments}

\subsection{Experimental Setup}

\subsubsection{Datasets and Metrics.}
We evaluate on eight IQA benchmarks: in-the-wild KonIQ~\cite{hosu2020koniq}, SPAQ~\cite{fang2020spaq}, and LIVE-Wild~\cite{ghadiyaram2015livewild}; restoration-oriented PIPAL~\cite{gu2020pipal}; synthetic KADID~\cite{lin2019kadid} and CSIQ~\cite{larson2010csiq}; and AI-generated AGIQA-3K~\cite{li2023agiqa3k} and AIGIQA-20K~\cite{li2024aigiqa20k}.
We rescale mean opinion scores (MOS) to $[0,5]$ for all datasets. We use the Pearson linear correlation coefficient (PLCC) to quantify the linear association between predictions and MOS, and the Spearman rank-order correlation coefficient (SRCC) to compare their rankings.

\begin{table*}[!t]
\centering
\setlength{\tabcolsep}{1.2mm}
\renewcommand{\arraystretch}{1.15}
\begin{tabular}{c|c|ccccccc|c}
\shline
Category & Methods & KonIQ & SPAQ & LiveW & PIPAL & KADID & CSIQ & AGIQA-3K & AVG.\\
\hline
\multirow{8}{*}{\shortstack{Non-MLLM\\Deep-learning}}
& DBCNN & 0.884 & 0.812 & 0.773 & 0.384 & 0.497 & 0.586 & 0.730 & 0.667 \\
& (TCSVT '20) & /0.875 & /0.806 & /0.755 & /0.381 & /0.484 & /0.572 & /0.641 & /0.645 \\
& HyperIQA & 0.917 & 0.791 & 0.772 & 0.410 & 0.506 & 0.752 & 0.702 & 0.693 \\
& (CVPR '20) & /0.906 & /0.788 & /0.749 & /0.403 & /0.468 & /0.717 & /0.640 & /0.667 \\
& CLIP-IQA+ & 0.909 & 0.866 & 0.832 & 0.427 & 0.653 & 0.772 & 0.736 & 0.742 \\
& (AAAI '23) & /0.834 & /0.758 & /0.832 & /0.452 & /0.465 & /0.627 & /0.636 & /0.658 \\
& RALI & 0.939 & 0.897 & \best{0.896} & \best{0.528} & \secondbest{0.723} & 0.828 & 0.779 & \secondbest{0.799} \\
& (ICLR '26) & /0.922 & /0.897 & /\secondbest{0.876} & /\best{0.527} & /\secondbest{0.725} & /0.788 & /0.715 & /0.779 \\
\hline
\multirow{4}{*}{\shortstack{MLLM\\Score}}
& C2Score & 0.923 & 0.867 & 0.786 & 0.354 & 0.500 & 0.735 & 0.777 & 0.706 \\
& (NeurIPS '24) & /0.910 & /0.860 & /0.772 & /0.342 & /0.453 & /0.705 & /0.671 & /0.673 \\
& DeQA & \best{0.953} & 0.895 & 0.892 & 0.472 & 0.694 & 0.787 & 0.809 & 0.786 \\
& (CVPR '25) & /\best{0.941} & /0.896 & /\best{0.879} & /0.478 & /0.687 & /0.744 & /0.729 & /0.765 \\
\hline
\multirow{8}{*}{\shortstack{MLLM\\Reasoning}}
& VisualQuality-R1 & 0.923 & 0.891 & 0.874 & 0.441 & 0.712 & 0.712 & \best{0.822} & 0.768 \\
& (NeurIPS '25) & /0.908 & /0.892 & /0.849 & /0.438 & /0.711 & /0.662 & /\secondbest{0.767} & /0.747 \\
& Q-Insight & 0.918 & 0.903 & 0.870 & 0.458 & 0.702 & 0.685 & 0.816 & 0.765 \\
& (NeurIPS '25) & /0.895 & /0.899 & /0.839 & /0.435 & /0.702 & /0.640 & /0.766 & /0.739 \\
& IQA-T1 & 0.942 & \secondbest{0.905} & 0.888 & 0.480 & 0.686 & \secondbest{0.850} & 0.816 & 0.795 \\
& (ECCV '26) & /0.925 & /\best{0.908} & /0.860 & /0.490 & /0.708 & /\best{0.840} & /0.754 & /\secondbest{0.784} \\
& \textbf{Q-Compass} & \secondbest{0.948} & \best{0.906} & \secondbest{0.893} & \secondbest{0.501} & \best{0.739} & \best{0.852} & \secondbest{0.818} & \best{0.808} \\
& \textbf{(Ours)} & /\secondbest{0.937} & /\secondbest{0.905} & /0.852 & /\secondbest{0.502} & /\best{0.732} & /\secondbest{0.795} & /\best{0.769} & /\best{0.785} \\
\shline
\end{tabular}
\caption{PLCC/SRCC comparison across IQA benchmarks. All methods are trained on KonIQ and tested on all datasets. The best and second-best results in each setting are highlighted in bold and underlined, respectively.}
\label{tab:single_domain_score}
\end{table*}

\begin{figure*}[!t]
\centering
\includegraphics[width=\textwidth]{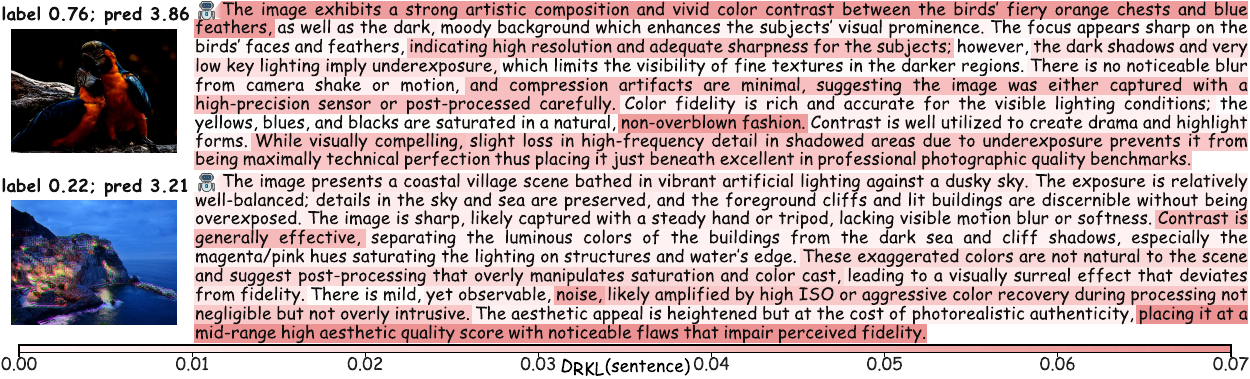}
\caption{Sentence-level LCRD loss on high-error predictions. Darker red denotes greater sentence-level reverse-KL discrepancy under Equation~\eqref{eq:qcrd_reverse_kl}, which LCRD minimizes to suppress miscalibrated reasoning patterns.}
\label{fig:qrcd_sentence_loss}
\end{figure*}

\begin{table*}[t]
\centering
\setlength{\tabcolsep}{1.2mm}
\begin{tabular}{c|c|c|c|c|c|c|c|c}
\shline
\multicolumn{2}{c|}{Module} & \multicolumn{2}{c|}{In-domain} & \multicolumn{3}{c|}{Out-of-domain} & \multicolumn{2}{c}{AVG.} \\
\hline
LDTE & LCRD & KonIQ & AIGIQA-20K & SPAQ & LiveW & KADID & In-domain & Out-of-domain \\
\hline
$\times$ & $\times$ & 0.920 / 0.915 & 0.904 / 0.889 & 0.882 / 0.887 & 0.872 / 0.831 & 0.689 / 0.684 & 0.912 / 0.902 & 0.814 / 0.801 \\
\hline
$\surd$ & $\times$ & 0.941 / 0.928 & 0.924 / 0.900 & 0.904 / 0.889 & 0.889 / 0.845 & 0.731 / 0.722 & 0.933 / 0.914 & 0.841 / 0.819 \\
\hline
$\times$ & $\surd$ & 0.928 / 0.916 & 0.912 / 0.904 & 0.892 / 0.881 & 0.882 / 0.842 & 0.714 / 0.706 & 0.920 / 0.910 & 0.829 / 0.810 \\
\hline
$\surd$ & $\surd$ & 0.948 / 0.937 & 0.929 / 0.907 & 0.906 / 0.905 & 0.893 / 0.852 & 0.739 / 0.732 & 0.939 / 0.922 & 0.846 / 0.830 \\
\shline
\end{tabular}
\caption{Ablation on LDTE and LCRD. In-domain models train on each dataset's training set and test on its test set (AIGIQA-20K inputs include generation prompts). Out-of-domain models train on KonIQ and test on the full target datasets.}
\label{tab:module_ablation}
\end{table*}

\subsubsection{Implementation Details.}
We adopt the Qwen3-VL-8B-Instruct~\cite{bai2025qwen3vl} model.
For each training input, GRPO samples a group of $N=8$ responses. We set the KL coefficient to $1\times10^{-2}$.
For LDTE, we set the replacement ratio to $\eta=0.25$ and use $\epsilon=0.70$, $\tau_{\mathrm{span}}=0.10$, $\alpha=0.6$, and $K=10$.
For LCRD, we weight the reasoning distillation loss by $\lambda_{\mathrm{think}}=0.02$.
We apply Low-Rank Adaptation (LoRA) with rank 32 and scaling factor 64 to the language modules, excluding the visual modules.
We optimize the model with AdamW~\cite{loshchilov2019decoupled}, using a learning rate of $5\times10^{-5}$ and weight decay of $1\times10^{-2}$.
We train for up to 20 epochs with early stopping and a total batch size of 128 across eight NVIDIA H100 GPUs.
\subsection{Comparison with State-of-the-Art Methods}

\subsubsection{Compared Methods.}
We compare Q-Compass against representative methods from three IQA families.
Non-MLLM deep models include DBCNN~\cite{zhang2020dbcnn}, HyperIQA~\cite{su2020blindly}, CLIP-IQA+~\cite{wang2023clipiqa}, and RALI~\cite{zhao2025reasoningrepresentation}.
For MLLM-based scoring, we compare with C2Score~\cite{zhu2024c2score} and DeQA~\cite{deqa_score}.
MLLM-based reasoning IQA methods include VisualQuality-R1~\cite{sun2025visualqualityr1}, Q-Insight~\cite{li2025qinsight}, and IQA-T1~\cite{wu2026iqat1}.

\subsubsection{Main Results.} As shown in Table~\ref{tab:single_domain_score}, Q-Compass achieves the highest average PLCC and SRCC. Compared with GRPO-based Q-Insight and VisualQuality-R1, Q-Compass shows notable gains on synthetic datasets, improving KADID PLCC by 5.3\% relative to Q-Insight and CSIQ PLCC from 0.685 to 0.852. This suggests that exposing high-value, label-proximate trajectories missed by ordinary rollouts mitigates the gradient-starvation and localized-convergence failures common in continuous scoring tasks. These gains are achieved without the inference-time perceptual tools required by IQA-T1, as Q-Compass internalizes quality-aware reasoning through label-conditioned distillation during training.

\subsection{Ablation on LDTE}
\subsubsection{Convergence Behavior.}
To guarantee a fair comparison, we retrain Q-Insight on the backbone of Qwen3-VL-8B-Instruct following its original training configurations strictly. Figure~\ref{fig:pctr_ablation}(a) shows that the continuous closeness reward $R_i^{\mathrm{close}}$ smooths the mean absolute error (MAE) curve relative to Q-Insight, but barely lowers the convergence floor.
Only LDTE substantially reduces the terminal MAE to 0.1508, approximately 53\% below Q-Insight, by exposing high-value trajectories near the label that ordinary policy sampling rarely reaches.
Thus, continuous feedback stabilizes the optimization path, whereas label-neighborhood exploration determines where it converges.
As shown in Table~\ref{tab:module_ablation}, LDTE improves the average in-domain PLCC/SRCC from 0.912/0.902 to 0.933/0.914 and the out-of-domain averages from 0.814/0.801 to 0.841/0.819.

\subsubsection{Policy Compatibility of Explored Trajectories.}
\begin{figure}[t]
\centering
\includegraphics[width=\columnwidth]{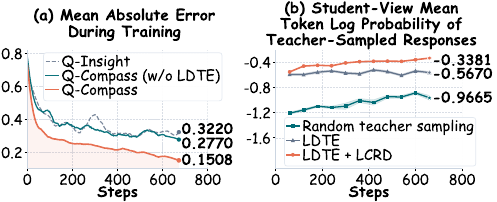}
\caption{Ablation on LDTE. (a) LDTE explores label-neighborhood trajectories that improve convergence. (b) Dual-view decoding reduces their off-policy mismatch, which LCRD further narrows during training.}
\label{fig:pctr_ablation}
\end{figure}

To evaluate the effectiveness of LDTE's dual-view fused decoding, Figure~\ref{fig:pctr_ablation}(b) reports the mean token log probability, under the original prompt, assigned to responses obtained under different trajectory-generation and training settings.
Compared with trajectories randomly sampled from the teacher view, those produced by dual-view fused decoding preserve the intended anchor scores while remaining substantially more compatible with the original policy: their mean token log probability reaches $-0.567$ and further increases to $-0.338$ after LCRD.
By contrast, responses randomly sampled from the teacher view achieve only $-0.9665$, indicating severe deviation from the original policy.
Replacing LDTE's dual-view fused decoding with random samples from the teacher view also causes training to fail, leaving the model unable to produce correctly formatted quality scores.

\subsection{Ablation on LCRD}
\subsubsection{Sentence-Level Loss Behavior.}
After fine-tuning, LCRD aligns the linguistic and evaluative styles of the original-prompt student and label-conditioned teacher views.
Figure~\ref{fig:qrcd_sentence_loss} shows that the remaining losses concentrate on critical quality-sensitive sentences assessing exposure, detail loss, and saturation rather than broad syntactic disagreement.
Context-setting claims such as ``strong artistic composition'' or ``vibrant artistic lighting'' can also receive high loss because they establish evaluative priors for the final judgment.
LCRD therefore forces the policy to correct these skewed initial priors, directing the regularization toward perceptually salient features and mitigating reward hacking without over-regularizing non-quality content.

\subsubsection{Assimilation of LDTE Trajectories.}
As shown in Figure~\ref{fig:pctr_ablation}(b), with the addition of the LCRD loss, the reasoning distillation branch minimizes the discrepancy between the two views, assigning a significantly higher likelihood, from $-0.567$ to $-0.338$, to these label-directed trajectories.
This indicates that LCRD effectively enhances the policy compatibility of LDTE-generated trajectories, yielding the optimal joint performance reported in Table~\ref{tab:module_ablation}.

\begin{table}[h]
\centering
\small
\renewcommand{\arraystretch}{1.15}
\setlength{\tabcolsep}{1.2mm}
\begin{tabular}{c|c|c|c|c}
\shline
Judge & Qwen-3.7 & Doubao-2.1 & GPT-5.6 & Claude-4.8 \\
\hline
Win rate & 64.62\% & 72.01\% & 69.03\% & 61.39\% \\
\shline
\end{tabular}
\caption{Blind pairwise comparison of reasoning faithfulness on KonIQ under four MLLM judges.}
\label{tab:reasoning_faithfulness}
\end{table}

\subsubsection{Reasoning-Faithfulness Gains.}
Four independent MLLM judges perform a blind pairwise comparison on KonIQ.
Given each image, its quality label, and both score-stripped reasoning chains, each judge selects the chain that best explains the label and matches the visible distortions.
All four judges favor Q-Compass over Q-Insight, with win rates of 61.39--72.01\% (Table~\ref{tab:reasoning_faithfulness}).
Qualitative feedback indicates that our method produces fewer hallucinated defects and tighter semantic coupling between identified distortions and the target rating.
Occasional failures occur when it misses the dominant artifact but attempts to justify the low rating with plausible alternative causes, such as sensor noise, suggesting that while label conditioning guides severity calibration, it does not fully replace localized perception.

\section{Conclusion}

In this paper, we revisit reasoning-based IQA methods and find their critical limitations during GRPO training: optimization-target bias and reasoning-supervision deficit.
Building on this, we propose Q-Compass, which introduces OPD and designs a label-conditioned policy view to serve as a training-time compass to steer label-directed trajectory sampling and orient quality-calibrated reasoning learning.
Under this unified framework, LDTE exposes high-value, label-proximate trajectories missed by ordinary policy sampling to restore stable label-directed score optimization, while LCRD enforces token-level distillation to provide process-level reasoning supervision. It achieves leading performance without relying on any external knowledge or tools. Label-conditioned self-guidance bridges reinforcement learning and continuous perceptual regression \mbox{for reliable} reasoning-centric perceptual quality assessment.
\section*{Acknowledgments}
This work is supported by NSFC of China under Grants 62622125, 62672410, 62576267, 62301432, and 62306240.

\bibliography{aaai2027}
\end{document}